\documentclass[letterpaper,journal]{IEEEtran}
\usepackage{listings}
\usepackage{amssymb}
\usepackage[dvipsnames]{xcolor} 
\usepackage{hyperref}
\usepackage{graphicx}
\usepackage{multirow}
\usepackage{xurl}
\usepackage{lipsum}
\usepackage{lscape}
\usepackage{amsmath}
\usepackage{relsize}
\usepackage[figuresright]{rotating}
\usepackage{lineno}
\usepackage{algorithm}
\usepackage{algpseudocode}
\usepackage{comment}
\usepackage{nomencl}
\makenomenclature
\usepackage{calc}
\usepackage[T1]{fontenc}
\usepackage[caption=false,font=footnotesize]{subfig}
\usepackage{tikz}
\usetikzlibrary{fit}
\usepackage{float}
\usepackage[section]{placeins}
\usepackage{orcidlink}
\usepackage{setspace}
\usepackage{tabularx}
\usepackage{array}
\usepackage{makecell}
\usepackage{threeparttable}
\usepackage{booktabs}
\hypersetup{
  colorlinks,
  citecolor=Violet,
  linkcolor=Red,
  urlcolor=Blue}

\begin{document}
\title{\bf \Large{Interpretable Multi-Expert Ordinal Learning for Eggshell Translucency Assessment}}
\author{Bishal~Adhikari$^1$, Emma~Lovell$^1$, Leticia~Orellana$^2$, Kenneth~Macklin$^2$, \\ Duarte~Neves$^3$, Jessica~Drewry$^{1*}$, and Dong~Chen$^{1*}$%
\thanks{$^{1}$Bishal Adhikari, Emma Lovell, Jessica Drewry, and Dong Chen are with the Department of Agricultural and Biological Engineering, Mississippi State University, MS 39762, USA. Emails: {\tt \{ba974, ekl131, jdrewry, dc2528\}@msstate.edu}.}%
\thanks{$^{2}$Leticia Orellana and Kenneth Macklin are with the Department of Poultry Science, Mississippi State University, Mississippi State, MS 39762, USA. Emails: {\tt \{lao112, ksm137\}@msstate.edu}.}%
\thanks{$^{3}$Duarte Neves is with Zinpro Corp., Eden Prairie, MN 55344, USA. Email: {\tt duarte.neves@pilgrims.com}.}%
\thanks{$^*$Dong Chen and Jessica Drewry are the corresponding authors.}%
\thanks{This work has been submitted to the IEEE for possible publication. Copyright may be transferred without notice, after which this version may no longer be accessible.}}

\maketitle

\begin{abstract}
Eggshell translucency is an important indicator of egg quality, and highly translucent eggs have been associated with reduced hatchability, increased bacterial penetration, and lower consumer acceptance. In practice, translucency is evaluated using images or direct observation of candled eggs, where experts assign eggs to a small number of ordinal categories. However, translucency varies continuously across eggs, and different experts often apply grading boundaries differently, leading to inconsistent assessments. As a result, it remains unclear whether the observed disagreement reflects true differences among eggs or differences in how experts interpret the grading scale. To improve the consistency and interpretability of eggshell translucency assessment, we propose an interpretable, multi-expert framework that combines self-supervised visual feature learning with ordinal classification. A BYOL-ConvNeXt encoder first learns visual representations without translucency labels, after which an ordinal model estimates the underlying translucency score and applies expert-specific thresholds to predict each expert's grade. The model was developed from images of 2,878 candled broiler eggs. Across 8,607 expert ratings, the proposed model achieved an out-of-fold accuracy of 77.8\% and a negative log-likelihood of 0.580. The learned grading thresholds revealed that experts generally evaluated eggs along the same underlying translucency spectrum but differed in where they placed the boundaries between grading categories. The proposed framework achieved competitive predictive performance while preserving interpretability, providing a transparent approach for automated translucency assessment and supporting more consistent and standardized grading practices.
\end{abstract}


\section{Introduction}

Every year, the US poultry industry produces more than a hundred billion chicken eggs. In 2025, approximately ninety billion were marketed as table eggs for human consumption, while another fifteen billion were used as hatching eggs sent to commercial incubation systems \cite{NASS2026}. In both markets, eggshell quality is a critical determinant of product value. The shell is the primary barrier against bacterial contamination of table eggs \cite{Xuan2024}, and in hatching eggs, it regulates water vapor loss during the 21-day incubation period, so shell defects can reduce hatchability and increase embryonic mortality \cite{KroetzNeto2024}. 
Because many direct assessments of shell structure and strength are destructive \cite{Wang2017}, non-destructive optical indicators of shell quality are of considerable practical interest.

Eggshell translucency is one such indicator. Under candling, translucent regions appear as bright spots where light transmission through the shell is enhanced, and the number, size, and distribution of these regions determine the perceived degree of translucency \cite{WANG2026}. The trait has been associated with greater weight loss during incubation, reduced hatchability and increased embryonic mortality \cite{KroetzNeto2024}, increased bacterial penetration \cite{Chousalkar2010}, and lower consumer acceptance \cite{Xuan2024}. These effects are thought to arise, at least in part, from differences in eggshell membrane structure and integrity \cite{Wang2017}. However, translucency is not a direct measure of a single shell property. For example, translucent eggs may possess thicker calcified shells, and the phenotype likely reflects the combined effects of moisture retention within the mammillary layer, shell mineralization, and membrane-shell adhesion \cite{Wang2017,Orellana2023,Xuan2024}. Consequently, there is no physical gold standard against which a translucency assessment can be verified. The grade assigned by an expert during candling is, therefore, the standard reference measurement in both research and commercial practice, and the consistency with which experts assign that grade bounds the reliability of such a grading system.

Manual grading, however, provides a fragile reference. It divides the continuous variation in translucency into 
a few ordered categories based on the appearance of translucent spots. 
Nevertheless, no standard grading scale exists, with previous studies using 
between two and five categories \cite{Wang2019,Liu2023,Xuan2024,Morris2025}. 
Discretizing continuous variation results in information loss and makes 
the assigned categories sensitive to the placement of category boundaries 
\cite{altman2006dichotomizing,maccallum2002practice}. Experts may therefore 
assign different grades to the same egg creating disagreements across the samples in translucency grade assignment. Despite widespread reliance on visual grading, 
the extent and nature of such disagreements remain insufficiently 
characterized.

Image-based methods have made translucency assessment more quantitative. Wang et al.~\cite{Wang2019} quantified translucent regions using spot characteristics 
and the Ratio of Spot Area (RSS), which increased from 1.34\% to 11.89\% 
across four visual grades demonstrating a monotonic increase. More recently, Castro et al.~
\cite{CastroJunior2025} estimated percentage translucency from backlit 
images and trained classifiers to reproduce three-category visual 
assessments. Although these studies show that translucency can 
be quantified from images, considerable overlap between adjacent grades 
\cite{Wang2019} and reduced classification accuracy for the highest 
grade \cite{CastroJunior2025} suggest that visual categories are not 
clearly separated. When expert grades are treated as ground truth, 
classification errors may reflect inconsistencies in grading rather 
than limitations of image analysis. Improving automated assessment may 
therefore require modeling the grading process itself.

While noisy-label learning often treats annotator disagreement as 
labeling error \cite{frenay2014classification,song2022learning,
northcutt2021pervasive}, disagreement can also reflect systematic 
differences in human interpretation of the task \cite{aroyo2015truth,
peterson2019human,uma2021learning,plank2022problem,schmarje2022one}. 
Multi-annotator learning addresses this by retaining individual 
annotations rather than reducing them to a single consensus label. 
Existing approaches model annotator behavior through learned confusion 
matrices \cite{tanno2019learning}, instance-dependent observation models 
\cite{herde2023multiannotator}, or probabilistic models of ordinal 
annotations \cite{lakshminarayanan2013inferring}. However, many approaches 
represent the underlying target as a discrete class 
\cite{tanno2019learning,gao2022learning,herde2023multiannotator,
nguyen2024noisy}. For translucency, disagreement may instead arise 
because experts place category boundaries differently along the same 
continuous scale. Although categorical models can reproduce such 
disagreement, they do not directly identify these boundaries. This 
distinction remains unaddressed in existing image-based translucency 
assessment methods \cite{Wang2019,CastroJunior2025}.

To address this gap, we frame multi-expert eggshell translucency grading 
as a continuous ordinal assessment, in which each egg receives a shared 
image-derived score and each expert applies their own thresholds to 
assign a grade. This formulation represents expert disagreement directly 
through differences in category boundaries. To avoid explicitly shaping 
the image representation through expert grades, we use self-supervised 
learning with Bootstrap Your Own Latent (BYOL) \cite{grill2020byol} 
and a ConvNeXt backbone \cite{liu2022convnet}. The encoder is then 
frozen, and only the shared score mapping and expert-specific thresholds 
are fitted using the observed ratings. Although some images used during 
pretraining were subsequently included in the ordinal analysis, no 
translucency grades were used during representation learning.

Using candling images of 2,878 eggs graded by three experts, this study addresses three questions: (1) Do experts share a common ordering of eggs along the translucency continuum despite disagreeing on categorical grades? (2) Where do individual experts place their grading boundaries on that continuum? (3) How much of the observed disagreement do boundary differences explain, relative to more flexible multi-annotator models? In answering them, this study makes three primary contributions.
\begin{itemize}
    \item We propose an interpretable, expert-aware ordinal framework that represents each egg's position on a shared image-derived translucency continuum and models individual grading behavior using expert-specific decision thresholds. These thresholds enable direct interpretation and quantitative comparison of how experts assign translucency grades.
    \item We benchmark the proposed framework against four state-of-the-art multi-annotator learning methods, demonstrating competitive predictive performance with fewer, directly interpretable parameters.
    \item We reveal systematic differences in expert grading thresholds despite a largely shared ordering of egg translucency, highlighting the consistency underlying expert disagreement. To facilitate reproducibility and further research, the source code and implementation details are publicly available at 
     \url{https://github.com/WinnerBishal/MELT-for-egg}.
\end{itemize}

Together, these contributions support more transparent and consistent automated translucency assessment by separating each egg's underlying translucency score from the expert-specific thresholds used to assign categorical grades.

\section{Material and Methods}
This section describes the egg samples, candling image acquisition, expert grading procedure, self-supervised representation learning, and multi-expert ordinal modeling framework used in this study. 

\begin{figure}[!t]
    \centering
    \includegraphics[width=\columnwidth]{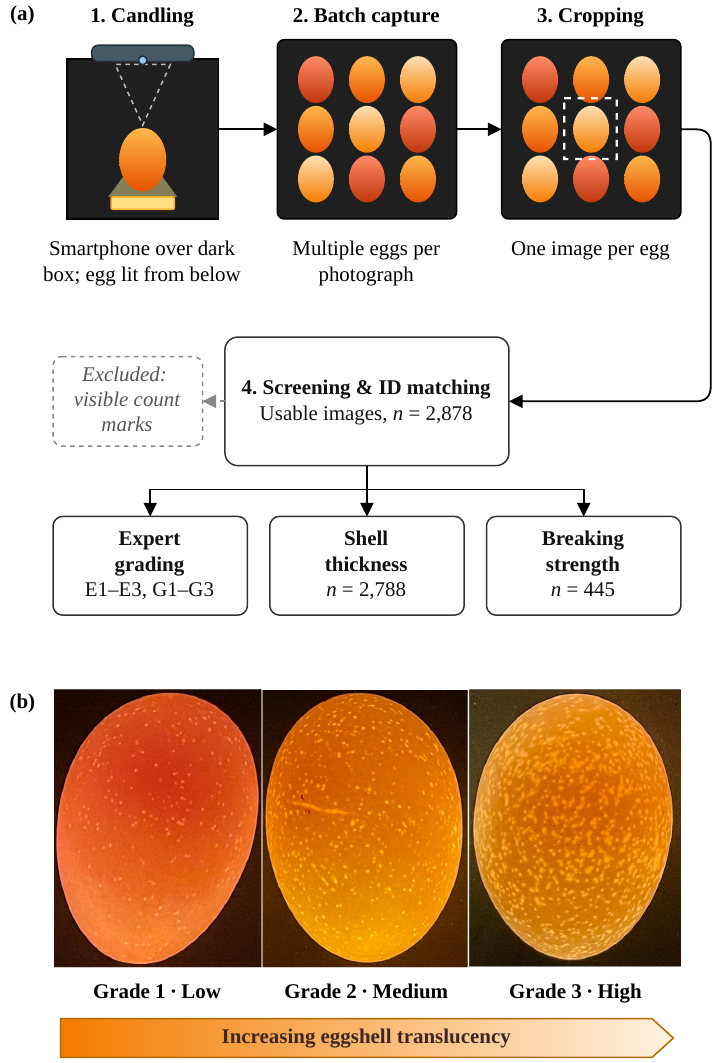}
    \caption{Candling image acquisition, data processing, and representative translucency grades. (a) Workflow for candling, batch image capture, individual-egg cropping, image screening, identifier matching, and linkage with expert grades and physical shell measurements. (b) Representative eggs unanimously graded by all three experts as Grade 1 (low), Grade 2 (medium), and Grade 3 (high) translucency.}
    \label{fig:egg_image}
\end{figure}

\begin{table*}[!t]
\centering
\caption{Distribution of Eggshell Translucency Grades Assigned by the Three Experts}
\label{tab:grade_distribution}
\begin{tabular}{lrrrrr}
\toprule
Expert & Eggs rated & \multicolumn{3}{c}{Grade, $n$ (\%)} & Mean grade \\
\cmidrule(lr){3-5}
 & & 1 & 2 & 3 & \\
\midrule
E1 & 2,878 & 248 (8.6) & 1,799 (62.5) & 831 (28.9) & 2.20 \\
E2 & 2,851 & 167 (5.9) & 699 (24.5) & 1,985 (69.6) & 2.64 \\
E3 & 2,878 & 305 (10.6) & 1,848 (64.2) & 725 (25.2) & 2.15 \\
\midrule
All ratings & 8,607 & 720 (8.4) & 4,346 (50.5) & 3,541 (41.1) & 2.33 \\
\bottomrule
\end{tabular}

\vspace{4pt}
\footnotesize\textit{Note:} Percentages are calculated among the eggs rated by each expert. Mean grade is the average of the grade codes 1--3 and summarizes each expert's overall tendency toward higher grades.
\end{table*}

\subsection{Dataset, grading, and agreement analysis}
This subsection describes the eggs, image acquisition, and expert grading (Section \ref{sec_data_acq}) and then characterizes agreement among the three experts (Section \ref{sec_inter_rater}). The agreement analysis motivated the modeling approach described in Sections \ref{sec_expert_specific} and \ref{sec_comparison_methods}.

\subsubsection{Data acquisition and processing} \label{sec_data_acq}
The initial dataset comprised 3,200 eggs collected from four commercial 
hatchery flocks of Ross 708 broiler breeders mated with Yield Plus (YP) 
males across the United States. The four flocks were 39, 40, 40, and 44 weeks 
of age at collection, and the eggs were stored for four days at 
$65^{\circ}\mathrm{F}$ to $68^{\circ}\mathrm{F}$ before translucency grading.

Figure~\ref{fig:egg_image}(a) illustrates the image acquisition and 
processing workflow. Eggs were illuminated from below in a dark enclosure 
and photographed from above using a smartphone. Photographs containing 
multiple eggs were cropped into individual egg images, screened, and 
matched to their corresponding identifiers. After excluding images with 
visible count markings, 2,878 usable egg images remained. Shell thickness 
and breaking strength measurements were available for 2,788 and 445 eggs, 
respectively, obtained using a non-destructive Precision Ultrasonic 
Eggshell Thickness Gauge and an Eggshell Force Reader (both from Orka 
Food Technology).

The three experts (E1, E2, and E3) independently evaluated the candled images 
using common reference images and assigned one of three ordered 
translucency grades: low (Grade 1), medium (Grade 2), and high (Grade 3).
Figure~\ref{fig:egg_image}(b) shows representative unanimously graded 
eggs, illustrating the increasing number, size, and spatial extent of 
bright translucent regions across grades. All three experts rated 2,851 
eggs, while the remaining 27 were rated only by E1 and E3, yielding 
8,607 observed ratings. Missing ratings were not imputed. 
Table~\ref{tab:grade_distribution} summarizes the grade distributions 
for each expert.

\subsubsection{Inter-rater agreement}
\label{sec_inter_rater}
\label{sec:interrater}

Inter-rater agreement was assessed using pairwise exact agreement, 
quadratic-weighted Cohen's $\kappa$ \cite{cohen1968kappa}, and 
ordinal Krippendorff's $\alpha$ \cite{krippendorff2018content}, 
with the latter accommodating missing ratings. Among eggs rated 
by all three experts, disagreement was further characterized as 
unanimous agreement, adjacent-grade disagreement, or disagreement 
spanning Grades~1 and~3. Expert-specific grade distributions are 
summarized in Table~\ref{tab:grade_distribution}, and definitions 
of the agreement coefficients are provided in 
Appendix~\ref{app:Inter-rater-analysis}. The outcomes of the inter-rater agreement analysis are presented in Section~\ref{sec:inter_rater_results}.

\begin{figure*}[!t]
    \centering
    \includegraphics[width=1\linewidth]{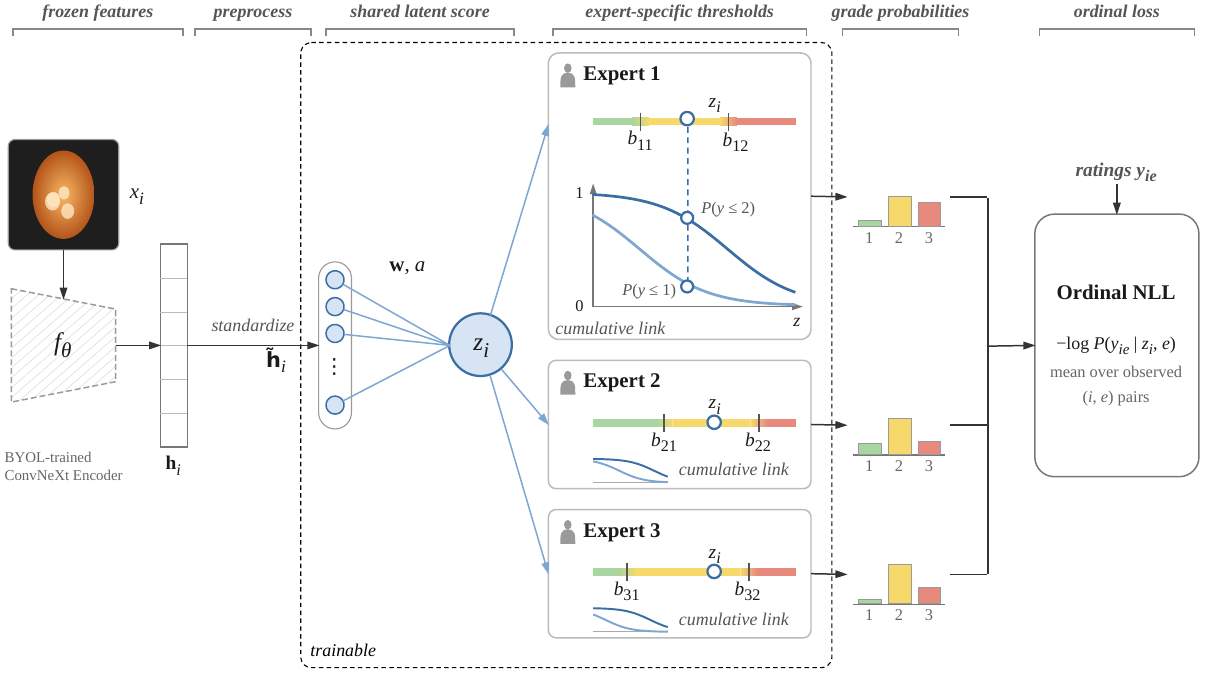}
    \caption{Multi-expert ordinal threshold model. Frozen BYOL-ConvNeXt features of each candling image are standardized and linearly mapped to a latent translucency score $z_i$ shared by all experts. Each expert's pair of thresholds ($b_{e1}$, $b_{e2}$) converts $z_i$ into grade probabilities through a logistic cumulative link, so disagreement among experts is expressed solely as differences in threshold placement. Only the components inside the dashed box are trained (775 parameters), using the ordinal negative log-likelihood over observed ratings.}
    \label{fig:ordinal_thresh_archi}
\end{figure*}

\subsection{Expert-specific ordinal-threshold model}
\label{sec_expert_specific}
\label{sec:model}

The proposed model represents expert grading as different partitions 
of a shared image-derived ordinal continuum 
(Figure~\ref{fig:ordinal_thresh_archi}). A label-free image encoder 
extracts fixed features from each candling image 
(Section~\ref{sec:byol}), which are mapped to a shared latent score 
(Section~\ref{sec:latent}). Expert-specific thresholds then convert 
this score into grade probabilities (Section~\ref{sec:thresholds}). 
The training procedure is described in Section~\ref{sec:training}.

\subsubsection{Label-free image representation}
\label{sec:byol}

\begin{figure*}[!t]
    \centering
    \includegraphics[width=1\linewidth]{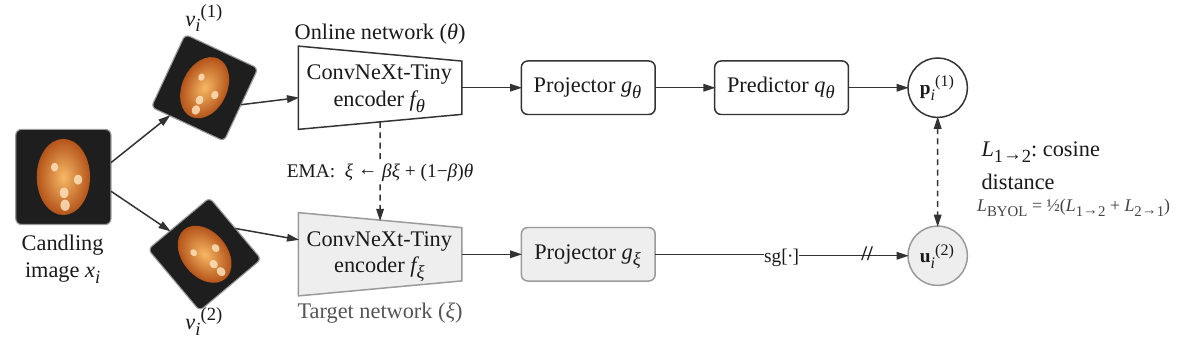}
    \caption{BYOL-ConvNeXt based label-free feature extraction architecture.}
    \label{fig:byol_convnext}
\end{figure*}

Image representations were learned without expert ratings using 
Bootstrap Your Own Latent (BYOL) \cite{grill2020byol} with a 
ConvNeXt-Tiny encoder \cite{liu2022convnet}. BYOL learns representations 
by aligning two independently augmented views of the same image without 
requiring labels or negative samples (Figure~\ref{fig:byol_convnext}).

The ImageNet-initialized encoder was pretrained for 50 epochs using 
Adam (batch size 32, learning rate $3\times10^{-4}$ with cosine decay, 
weight decay $10^{-4}$, and target network momentum $\tau=0.99$). 
Augmentations included random resized cropping ($224\times224$), 
horizontal flipping ($p=0.5$), color jitter ($p=0.8$; brightness, 
contrast, and saturation of 0.8, hue of 0.2), and grayscale conversion 
($p=0.2$).

Pretraining used 2,022 of the 2,878 images included in the ordinal 
analysis, making the evaluation partly transductive, although no 
expert ratings were used during representation learning. The remaining 
856 images were unseen during pretraining. The pretrained encoder 
was frozen and shared across all comparison models.

After pretraining, the projector and predictor were discarded. Images 
were resized to $224\times224$, converted to RGB, and normalized using 
ImageNet channel statistics without random augmentation. The encoder 
produced a fixed 768-dimensional representation for each egg:

\begin{equation}
\mathbf{h}_i = f_\theta(x_i) \in \mathbb{R}^{768}.
\label{eq:features}
\end{equation}

These representations served as the sole image-derived input to the 
subsequent grading models.

\subsubsection{Shared latent score}
\label{sec:latent}
Within each cross-validation fold, every feature of $\mathbf{h}_i$ was standardized using the mean and standard deviation estimated exclusively from the corresponding training partition. The resulting feature vector is denoted by $\tilde{\mathbf{h}}_i$ (Figure~\ref{fig:ordinal_thresh_archi}). A linear layer mapped the standardized representation to a scalar latent score:
\begin{equation}
z_i = \mathbf{w}^{\top}\tilde{\mathbf{h}}_i + a,
\label{eq:latent}
\end{equation}
where $\mathbf{w} \in \mathbb{R}^{768}$ and $a \in \mathbb{R}$ are learned parameters. The same value of $z_i$ received from Eq. ~\eqref{eq:latent} was supplied to the observation model for every expert. The formulation therefore assigns each egg a single position on a shared image-derived continuum while allowing the experts to differ in how they partition that continuum into grades.

The latent score was learned from the individual expert ratings and was not an output of BYOL training itself. It should consequently be interpreted as a rating-predictive visual score rather than as a directly validated physical measurement of translucency. Larger values of $z_i$ were defined to indicate a greater probability of receiving a higher translucency grade.

\subsubsection{Expert-specific thresholds}
\label{sec:thresholds}
The shared score places every egg on a common continuum, but each expert must still decide where on that continuum one grade ends and the next begins. These decisions are represented by expert-specific thresholds, which allow the experts to differ in grade usage without differing in how they order the eggs.
Let $y_{ie} \in \{1, 2, 3\}$ denote the grade assigned to egg $i$ by expert $e \in \{1, 2, 3\}$. Each expert was represented by two ordered thresholds, $b_{e1} < b_{e2}$, corresponding to the boundaries between Grades~1 and 2 and between Grades~2 and 3, respectively. Threshold ordering was enforced through a midpoint-and-width parameterization as defined in Eq.~\eqref{eq:threshold_param}.

\begin{equation}
d_e = \operatorname{softplus}(r_e) + \epsilon, \qquad
\tilde{b}_{e1} = m_e - \frac{d_e}{2}, \qquad
\tilde{b}_{e2} = m_e + \frac{d_e}{2},
\label{eq:threshold_param}
\end{equation}
where the softplus function is defined in Eq.~\eqref{eq:softplus}:
\begin{equation}
\operatorname{softplus}(r_e) = \ln(1 + \exp(r_e))
\label{eq:softplus}
\end{equation}
In these equations, $m_e$ and $r_e$ are unconstrained learned parameters and $\epsilon = 10^{-4} > 0$ prevents the two thresholds from becoming identical.

The likelihood is invariant to adding the same constant to the latent score and all thresholds. To resolve this location indeterminacy, Eq.~\eqref{eq:centering} was used to center the thresholds within the model:
\begin{equation}
b_{ek} = \tilde{b}_{ek} - \frac{1}{2E}\sum_{e'=1}^{E}\sum_{k'=1}^{2}\tilde{b}_{e'k'}, \qquad E = 3.
\label{eq:centering}
\end{equation}
The resulting thresholds therefore have a mean of zero and are expressed on the same latent coordinate system for all experts.

The ordinal output layer was based on the cumulative-link formulation for deep ordinal classification \cite{vargas2020cumulative}, in which learned image features are projected onto a one-dimensional score and a set of ordered thresholds partitions that score into ordinal categories, analogous to the latent-function and ordered-threshold structure of Gaussian-process ordinal regression \cite{chu2005gaussian}. The present formulation extends this construction to multi-expert grading: the image-derived score $z_i$ is shared among experts, while each expert has a separate pair of thresholds representing their grading boundaries. This structure also relates to probabilistic modeling of multi-annotator ordinal observations \cite{lakshminarayanan2013inferring}. Using the logistic link, the cumulative probabilities for expert $e$ are defined such that Eq.~\eqref{eq:cum1} represents the probability of assigning Grade 1, and Eq.~\eqref{eq:cum2} represents the probability of assigning Grade 2 or lower:
\begin{align}
P(y_{ie} \leq 1 \mid z_i, e) &= \sigma(b_{e1} - z_i), \label{eq:cum1}\\
P(y_{ie} \leq 2 \mid z_i, e) &= \sigma(b_{e2} - z_i), \label{eq:cum2}
\end{align}
where $\sigma(u) = \left(1 + \exp(-u)\right)^{-1}$. From these cumulative functions, the exact probabilities for each of the three discrete grades are derived. Specifically, Eq.~\eqref{eq:p1} isolates the probability of Grade 1, Eq.~\eqref{eq:p2} calculates the probability of Grade 2 as the interval between the two expert-specific thresholds, and Eq.~\eqref{eq:p3} captures the remaining probability mass for Grade 3:
\begin{align}
P(y_{ie} = 1 \mid z_i, e) &= \sigma(b_{e1} - z_i), \label{eq:p1}\\
P(y_{ie} = 2 \mid z_i, e) &= \sigma(b_{e2} - z_i) - \sigma(b_{e1} - z_i), \label{eq:p2}\\
P(y_{ie} = 3 \mid z_i, e) &= 1 - \sigma(b_{e2} - z_i). \label{eq:p3}
\end{align}
Thus, all experts received the same image-derived score but produced different grade probabilities through their respective thresholds. The positions of $b_{e1}$ and $b_{e2}$ describe where an expert transitions between adjacent grades, while the interval $b_{e2} - b_{e1}$ describes the range of the shared continuum predominantly allocated to Grade~2.

\subsubsection{Training objective and optimization}
\label{sec:training}

The model was trained by minimizing the negative log-likelihood over 
observed egg-expert ratings:
\begin{equation}
\mathcal{L}_{\mathrm{ordinal}} = -\frac{1}{|\mathcal{O}|}
\sum_{(i,e)\in\mathcal{O}} \log P(y_{ie} \mid z_i,e).
\label{eq:ordinal_nll}
\end{equation}
The loss was evaluated in log space for numerical stability.

Latent-layer weights were initialized to zero and expert thresholds 
from the training-set grade proportions. Parameters were optimized 
using AdamW \cite{adamw} with a batch size of 128 eggs for at most 
3,000 epochs. Weight decay was applied only to the latent-layer 
weights to avoid shrinking expert-specific threshold differences. 
Learning rate and weight decay were selected from the grid 
$[3\times10^{-4},10^{-3},3\times10^{-3}]\times[0,0.01,0.1]$. 
Hyperparameter selection, early stopping, and checkpoint selection 
were based on validation NLL within each cross-validation fold 
(Section~\ref{sec:cv}).

\subsection{Comparison methods and evaluation protocol}\label{sec_comparison_methods}
\label{sec:evaluation}
This section describes the models used for comparison (Section~\ref{sec:comparison_methods}), the cross-validation design (Section~\ref{sec:cv}), the evaluation metrics (Section~\ref{sec:metrics}), and the computing environment (Section~\ref{sec:implementation}).

\subsubsection{Comparison methods}
\label{sec:comparison_methods}

Two groups of comparison models were evaluated. The first group 
consisted of two simpler formulations used to examine the contribution 
of image information and expert-specific thresholds. The expert-marginal 
null model predicted grades solely from each expert's grade frequencies 
in the training partition, without using image features. The 
shared-threshold model retained the image-derived ordinal score but 
applied a common pair of thresholds to all experts. Comparison with 
the latter directly assessed the benefit of allowing expert-specific 
grading boundaries.

The second group consisted of four multi-annotator learning approaches 
representing different assumptions about expert disagreement: Tanno 
confusion \cite{tanno2019learning} and CrowdLayer-MW 
\cite{rodrigues2018deep}, which model disagreement through expert-specific 
categorical transformations; multi-task CORAL \cite{cao_rank_2020}, 
which allows independent expert-specific ordinal mappings; and MaDL 
\cite{herde2023multiannotator}, which models instance-dependent annotator 
behavior.

All image-based models used the same frozen BYOL-ConvNeXt features. 
Identical cross-validation folds and missing-rating masks were used 
across all models, with expert-specific grade probabilities used for 
evaluation. Detailed formulations of the comparison models are 
provided in Appendix~\ref{app:com_methods}.

\subsubsection{Evaluation metrics}
\label{sec:metrics}
Let $p_{iec}$ denote the predicted probability that expert $e$ assigns 
grade $c$ to egg $i$, $y_{ie}$ the observed grade, and $K=3$ the number 
of grades. Probabilistic performance was evaluated primarily using 
negative log-likelihood (NLL) and ranked probability score (RPS) 
\cite{Murphy1971ANO}, calculated over the set $\mathcal{O}$ of observed 
egg-expert ratings:

\begin{equation}
\mathrm{NLL} = -\frac{1}{|\mathcal{O}|}
\sum_{(i,e)\in\mathcal{O}} \log p_{ie,y_{ie}},
\label{eq:nll}
\end{equation}

\begin{equation}
\mathrm{RPS} = \frac{1}{|\mathcal{O}|(K-1)}
\sum_{(i,e)\in\mathcal{O}}\sum_{k=1}^{K-1}
\left(\sum_{c=1}^{k} p_{iec} -
\mathbb{1}\{y_{ie} \leq k\}\right)^{2},
\label{eq:rps}
\end{equation}

where $\mathbb{1}\{\cdot\}$ denotes the indicator function. NLL 
evaluates the probability assigned to the observed grade, while RPS 
additionally accounts for the ordinal distance between grades. Lower 
values indicate better performance for both metrics.

Hard predictions were obtained by selecting the grade with the highest 
predicted probability and evaluated using accuracy, macro-F1, mean 
absolute error (MAE), and quadratic weighted kappa (QWK) 
\cite{cohen1968kappa}.

Preservation of ordinal ordering was assessed using Spearman rank 
correlation between the observed grade and the expected predicted grade:

\begin{equation}
s_{ie} = \sum_{c=1}^{K} c\,p_{iec}.
\label{eq:expected_grade}
\end{equation}

Spearman correlations were calculated separately for each expert and 
macro-averaged to avoid confounding from differences in grade usage. 
All other metrics were calculated both per expert and across all 
observed egg-expert pairs. Missing ratings were excluded throughout.

\subsection{Cross-validation}
\label{sec:cv}
Model performance was evaluated using five-fold cross-validation at the 
egg level, with identical fold assignments across all models. In each 
iteration, three folds were used for training, one for hyperparameter 
and checkpoint selection, and one for testing. Feature standardization 
and other pre-processing parameters were estimated exclusively from the 
training partition and applied unchanged to the validation and test 
partitions. Predictions from the five held-out folds were combined to 
obtain out-of-fold predictions for the complete dataset, from which 
all predictive metrics were calculated.

\subsection{Implementation}
\label{sec:implementation}
Table~\ref{tab:environment} lists the hardware and software used in this study. Feature extraction and the end-to-end fine-tuning experiments were performed on GPU. All models trained on the frozen representation are linear heads over pre-extracted features and were therefore trained on CPU. A fixed random seed of 42 was used throughout. The complete implementation is available at \url{https://github.com/WinnerBishal/MELT-for-egg}.

\begin{table}[H]
\centering
\footnotesize
\setlength{\tabcolsep}{4pt}
\caption{Software and hardware environment.}
\label{tab:environment}
{\rmfamily
\begin{tabular}{@{}ll@{}}
\toprule
Component & Specification \\
\midrule
OS          & Ubuntu 24.04 LTS \\
CPU         & AMD Threadripper PRO 7965WX, 24 cores \\
Memory      & 125 GB \\
GPU         & 2 $\times$ NVIDIA RTX 5090, 32 GB each \\
Python      & 3.10 \\
Framework   & PyTorch 2.7.1 (CUDA 12.8) \\
            & torchvision 0.22.1 \\
Analysis    & NumPy, pandas, SciPy, scikit-learn \\
\bottomrule
\end{tabular}
}
\end{table}

\section{Results and Discussions}
\label{sec:results}

\subsection{Expert grade distributions and inter-rater agreement}
\label{sec:inter_rater_results}

The experts differed substantially in their use of the grading scale
(Table~\ref{tab:grade_distribution}). E1 and E3 predominantly assigned
Grade~2 (62.5\% and 64.2\%, respectively), whereas E2 assigned Grade~3
to 69.6\% of eggs, compared with 28.9\% and 25.2\% for E1 and E3.
Among the 2,851 eggs rated by all three experts, 1,090 (38.2\%) received
a unanimous grade, and overall ordinal Krippendorff's $\alpha$ was 0.388.
Pairwise agreement was highest between E1 and E3
(Table~\ref{tab:pairwise_agreement}).

Most disagreements were between adjacent grades (1,721 eggs; 60.4\%
of fully rated eggs), while only 40 eggs (1.4\%) received ratings
spanning Grades~1 and~3. Together with the differences in grade usage,
this pattern is consistent with experts applying different category
boundaries along a shared ordinal scale, although it does not establish
that fixed thresholds alone explain their disagreement.

\begin{figure}[H]
    \centering
    \includegraphics[width=0.8\linewidth]{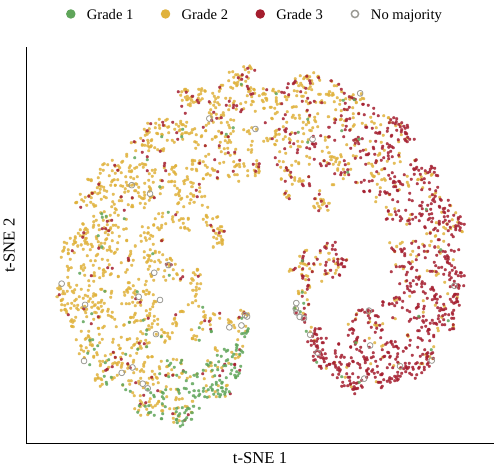}
    \caption{t-SNE representation of unsupervised BYOL training of ConvNeXt-tiny on egg dataset}
    \label{fig:tSNE_byol}
\end{figure}

\begin{table}[t]
    \centering
    \caption{Pairwise exact agreement and quadratic-weighted Cohen's 
    $\kappa$.}
    \label{tab:pairwise_agreement}
    \begin{tabular}{lrrr}
        \toprule
        Pair & Eggs, $n$ & Agreement (\%) & $\kappa_w$ \\
        \midrule
        E1--E2 & 2,851 & 52.7 & 0.45 \\
        E2--E3 & 2,851 & 47.1 & 0.39 \\
        E1--E3 & 2,878 & 75.6 & 0.61 \\
        \bottomrule
    \end{tabular}
\end{table}

\subsection{Ordinal structure in the label-free representation}
\label{sec:byol_structure}

Since label-free representations do not necessarily isolate a particular
factor of variation \cite{locatello2019challenging}, we examined whether
the frozen BYOL-ConvNeXt features contained an ordered structure
consistent with translucency. A t-SNE projection showed overlapping
grades, with Grade~2 occupying an intermediate region (Figure~\ref{fig:tSNE_byol}).
This observation was treated as qualitative evidence given the
limitations of t-SNE in preserving global distances
\cite{vandermaaten2008tsne}.

\begin{figure}[t]
    \centering
    \includegraphics[width=\linewidth]
    {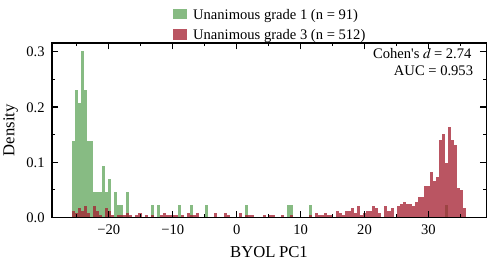}
    \caption{Out-of-fold PC1 scores for eggs unanimously assigned
    Grade~1 ($n=91$) or Grade~3 ($n=512$).}
    \label{fig:unanimous_pc1}
\end{figure}

For quantitative evaluation, PCA was fitted on standardized features
without the held-out eggs in each cross-validation fold, with the sign
of the first principal component (PC1) oriented using only training and
validation data. PC1 explained 61.5--61.9\% of the feature variance
across folds. Its out-of-fold scores achieved an absolute Spearman
correlation of 0.70 (95\% CI: 0.67--0.72) with the mean expert grade
and 0.62 with the majority grade. Among eggs unanimously assigned
Grade~1 ($n=91$) or Grade~3 ($n=512$), PC1 achieved an ROC-AUC of
0.953 and Cohen's $d=2.74$ (Figure~\ref{fig:unanimous_pc1}).
These findings indicate that the image representation already contained
substantial translucency-related ordinal structure without grade
supervision.

\subsection{Contribution of expert-specific thresholds}
\label{sec:performance}

Table~\ref{tab:progression} compares the expert-marginal null model
(Appendix~\ref{app:expert-marginal}), shared-threshold model
(Appendix~\ref{app:shared-threshold}), and proposed expert-specific
threshold model (Section~\ref{sec_expert_specific}). The shared-threshold
model improved probabilistic performance over the marginal null model
but yielded only a small increase in overall accuracy. Replacing shared
thresholds with expert-specific thresholds further reduced NLL by 0.1254
and RPS by 0.0273, while increasing accuracy by 10.9 percentage points
across the 8,607 observed ratings.

\begin{table}[t]
    \centering
    \caption{Out-of-fold performance of the marginal null,
    shared-threshold, and expert-specific threshold models.}
    \label{tab:progression}
    \label{tab:per_expert_threshold}
    \setlength{\tabcolsep}{3pt}
    \resizebox{\linewidth}{!}{%
    \begin{tabular}{lcccccc}
        \toprule
        & & & \multicolumn{4}{c}{Accuracy (\%)} \\
        \cmidrule(lr){4-7}
        Model & NLL & RPS & All & E1 & E2 & E3 \\
        \midrule
        Expert-marginal null
        & 0.8333 & 0.1392 & 65.44 & 62.51 & 69.62 & 64.21 \\
        Shared thresholds
        & 0.7063 & 0.1145 & 66.88 & 74.64 & 57.73 & 68.17 \\
        Expert-specific thresholds
        & 0.5809 & 0.0872 & 77.77 & 78.56 & 80.22 & 74.57 \\
        \bottomrule
    \end{tabular}%
    }
\end{table}

The benefit was particularly evident for E2, whose accuracy under
shared thresholds (57.7\%) was lower than that of the marginal null
model (69.6\%), but increased to 80.2\% with expert-specific thresholds.
This indicates that differences in grade usage could not be adequately
represented by a common pair of thresholds, even with image-dependent
prediction.

\subsection{Learned ordinal score and expert thresholds}
\label{sec:thresholds_results}

The performance gains observed in Section~\ref{sec:performance} 
motivated an examination of whether the learned latent score 
represented a common ordinal progression across experts and how 
each expert partitioned this progression into grades.

\begin{figure}[t]
    \centering
    \includegraphics[width=\linewidth]
    {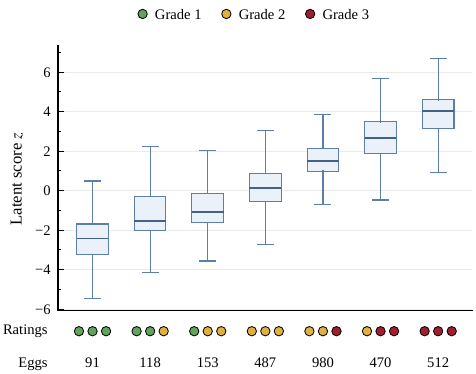}
    \caption{Out-of-fold latent scores across three-expert rating
    patterns, ordered by the sum of the assigned grades. Numbers
    above the distributions indicate the number of eggs per pattern.}
    \label{fig:rating_pattern_latent}
\end{figure}

The learned latent score $z$ was consistently associated with the 
grades assigned by all three experts, with out-of-fold Spearman 
correlations of 0.644, 0.626, and 0.551 for E1, E2, and E3, 
respectively. A similar progression was observed across three-expert 
rating patterns (Figure~\ref{fig:rating_pattern_latent}). The median 
latent score increased from $-2.42$ for eggs unanimously assigned 
Grade~1 (111) to 4.05 for those unanimously assigned Grade~3 (333), 
with intermediate rating patterns generally following the expected 
ordinal sequence. Across these patterns, the Spearman correlation 
between the sum of the three expert grades and the median latent 
score was 0.973. Thus, despite differences in categorical assignments, 
the ratings of all three experts were organized along a largely 
shared image-derived ordinal continuum.

\begin{figure}[t]
    \centering
    \includegraphics[width=\linewidth]
    {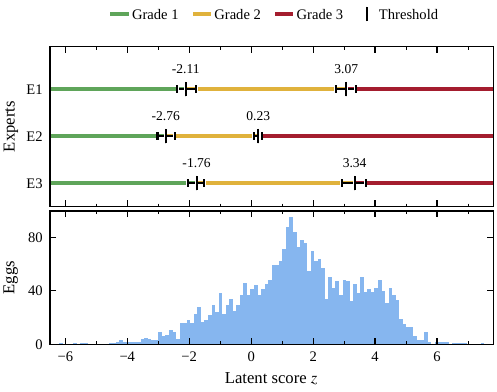}
    \caption{Learned expert-specific thresholds and the distribution
    of out-of-fold latent scores.}
    \label{fig:continuum}
\end{figure}

The learned thresholds revealed how individual experts partitioned 
this continuum differently (Figure~\ref{fig:continuum}). The mean 
Grade~1--2 and Grade~2--3 thresholds were $(-2.11, 3.07)$ for E1, 
$(-2.76, 0.23)$ for E2, and $(-1.76, 3.34)$ for E3. While E1 and E3 
exhibited similar intervals between thresholds (5.18 and 5.10 
latent-score units, respectively), the corresponding interval for 
E2 was substantially narrower (2.99 units). This difference arose 
primarily from E2 placing the Grade~2--3 boundary approximately 
three latent-score units below those of E1 and E3. Consequently, 
eggs that remained within the Grade~2 interval for E1 and E3 were 
more likely to receive Grade~3 from E2, providing a quantitative 
explanation for its greater use of the highest grade.

The threshold differences were stable under egg-level bootstrap 
resampling. E2 consistently exhibited a narrower Grade~2 interval, 
whereas the interval widths of E1 and E3 were not distinguishable. 
These findings identify a systematic difference in how E2 applied 
the grading scale and help explain the particularly poor performance 
of the shared-threshold model for this expert.

However, unanimously graded eggs were not consistently farther 
from the learned thresholds than eggs receiving different grades. 
The estimated thresholds therefore characterize systematic 
differences in grade usage rather than fully explaining disagreement 
at the individual-egg level.

\subsection{Comparison with alternative models}
\label{sec:comparison}

The preceding analyses showed that expert-specific thresholds captured a systematic and interpretable component of the observed grading differences. However, the inability of threshold proximity to fully explain disagreement at the individual-egg level suggests that experts may also differ in the visual information they use or in how they evaluate particular eggs. We therefore compared the proposed model with 
four multi-annotator learning methods that allow more flexible 
representations of expert behavior 
(Section~\ref{sec:comparison_methods}).

\begin{table}[H]
    \centering
    \caption{Out-of-fold performance and trainable parameter counts
    (excluding the frozen encoder).}
    \label{tab:model_comparison}
    \setlength{\tabcolsep}{3.5pt}
    \begin{tabular}{@{}lcccc@{}}
        \toprule
        Model & NLL & RPS & Accuracy
        & \shortstack{Trainable\\parameters} \\
        \midrule
        MaDL             & 0.5218 & 0.0812 & 0.7881 & 28,548 \\
        Tanno            & 0.5793 & 0.0909 & 0.7566 & 2,334 \\
        CrowdLayer-MW    & 0.5521 & 0.0856 & 0.7796 & 2,334 \\
        Multi-task CORAL & 0.5586 & 0.0837 & 0.7881 & 2,310 \\
        \textbf{Proposed}& 0.5809 & 0.0872 & 0.7777 & 775 \\
        \bottomrule
    \end{tabular}
\end{table}

As shown in Table~\ref{tab:model_comparison}, MaDL achieved the best 
probabilistic performance, with an NLL of 0.5218 and an RPS of 0.0812. 
The proposed model achieved an NLL of 0.5809 and an RPS of 0.0872, 
with a comparable NLL to Tanno but lower ordinal probabilistic 
prediction error. Differences in classification accuracy were 
relatively small among the highest-performing models. MaDL and 
multi-task CORAL achieved an accuracy of 78.8\%, followed by 
CrowdLayer-MW at 78.0\% and the proposed model at 77.8\%.

The differences in probabilistic performance are informative in 
the context of the structural assumptions of these models. While 
the proposed model constrains all experts to share a single ordinal 
score, multi-task CORAL allows each expert to learn an independent 
ordinal mapping from the image features. Its lower NLL and RPS 
suggest that some differences among experts may arise from how 
visual features are weighted rather than from threshold placement 
alone. Similarly, the improved performance of MaDL, which allows 
expert behavior to vary across individual eggs, suggests that 
additional instance-dependent variation remains beyond the 
fixed-threshold formulation.

\begin{table}[t]
    \centering
    \caption{Per-expert out-of-fold classification and ordinal 
    prediction performance.}
    \label{tab:per_expert_ordinal}
    \footnotesize
    \setlength{\tabcolsep}{2.5pt}
    \begin{tabular*}{\columnwidth}{@{\extracolsep{\fill}}llccccc@{}}
        \toprule
        Expert & Metric & MaDL & Tanno & CL-MW & CORAL & \textbf{Proposed} \\
        \midrule
        E1 & F1  & 0.739 & 0.711 & 0.732 & 0.711 & 0.675 \\
           & QWK & 0.661 & 0.626 &0.642 &0.640 &0.599 \\
           & MAE &0.198 &0.213 &0.207 &0.200 &0.220 \\
        \midrule
        E2 & F1  &0.681 &0.410 &0.631 &0.638 &0.619 \\
           & QWK &0.659 &0.431 &0.622 &0.643 &0.617 \\
           & MAE &0.196 &0.270 &0.210 &0.201 &0.207 \\
        \midrule
        E3 & F1  &0.650 &0.637 &0.643 &0.628 &0.648 \\
           & QWK &0.517 &0.502 &0.508 &0.503 &0.514 \\
           & MAE &0.271 &0.281 &0.276 &0.257 &0.265 \\
        \bottomrule
    \end{tabular*}

    \vspace{3pt}
    \footnotesize
    \textit{Note:} F1 denotes macro-F1; CL-MW denotes 
    CrowdLayer-MW; CORAL denotes multi-task CORAL.
\end{table}

The per-expert results (Table~\ref{tab:per_expert_ordinal}) further 
showed that MaDL achieved the highest macro-F1 and QWK for E1 and E2, 
whereas the proposed model performed comparably to the more flexible 
models for E3. Notably, the proposed model substantially outperformed 
Tanno for E2 across all three metrics, with QWK increasing from 
0.431 to 0.617 and MAE decreasing from 0.270 to 0.207. Although the 
proposed model did not consistently achieve the best predictive 
performance, its performance remained competitive despite the 
restriction of a shared ordinal score.

\begin{figure}[t]
    \centering
    \includegraphics[width=1\linewidth]{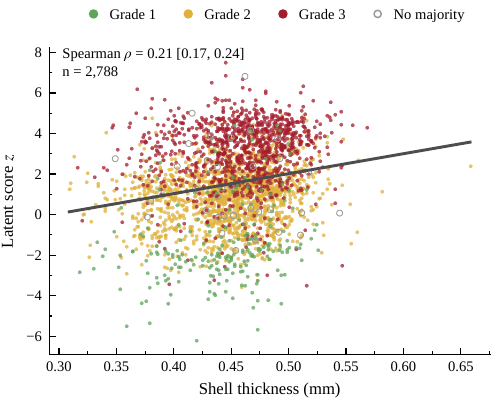}
    \caption{Relationship between the latent score $z$ and the shell thickness. Points colored by majority grade.}
    \label{fig:score_thickness}
\end{figure}

\subsection{Association with physical shell properties}
\label{sec:physical}

The out-of-fold latent scores were compared with shell thickness and
breaking strength, neither of which was used in model fitting or
selection. The score showed a weak positive association with thickness
($n=2{,}788$; Spearman's $\rho=0.21$, 95\% CI: 0.17--0.24), consistent
with the weak positive correlation ($r=0.20$, $P<0.05$)(Figure~\ref{fig:score_thickness}) reported for
high translucency in independent physical evaluations \cite{WANG2026}.
No meaningful monotonic association was observed with breaking strength
($n=445$; $\rho=0.01$, 95\% CI: $-0.08$ to 0.11).

Translucency arises from local moisture accumulation within the shell
\cite{talbot1974study}, influenced by fine-scale mineral, pore, and
membrane characteristics not fully represented by thickness or strength
\cite{bain1992eggshell,chousalkar2010recovery,xuan2023research,
Wang2017,Xuan2024}. The learned score therefore represents an
image-derived visual continuum associated with expert assessments
and only partially related to the physical shell properties examined
here. It should not be interpreted as a direct physical measurement
of translucency.

\section{Practical implications}
\label{sec:disc_practical}

The proportion of eggs classified as highly translucent ranged from 25.2\% to 69.6\% depending on the expert (Table ~\ref{tab:grade_distribution}). Consequently, translucency prevalence reported across hatcheries, flocks, or studies may not be directly comparable without accounting for differences in grading boundaries and scales.

Consistent with latent-trait measurement models \cite{grm1968}, 
the proposed formulation offers a simple approach to grader calibration. 
A new grader could assess a reference set of imaged eggs, and their 
thresholds could be estimated while keeping the image model fixed. 
This would provide a common basis for comparing grading behavior, 
harmonizing assessment scales, training technicians, and monitoring 
grading consistency over time.

For automated assessment, classifiers trained on individual or consensus 
grades may reproduce particular grading conventions rather than the 
underlying visual phenotype. A continuous score instead allows category 
boundaries to be explicitly defined and reported according to operational 
requirements. Furthermore, the use of smartphone images acquired through 
a simple candling setup makes the approach potentially suitable for 
low-cost on-site assessment.

\section{Limitations and Future Work}

This study was designed to examine the expert-specific grading behavior rather than to establish universal grading boundaries for the eggs. Nevertheless, the improved predictive performance of more flexible models suggests that additional sources of disagreement exists beyond what can be explained by thresholds placement. Thus, further validation across experts, breeder populations, hatcheries, and imaging conditions is needed to assess the generalization potential of the observed patterns. Moreover, relating the learned score to independent optical and shell microstructure measurements, as well as functional outcomes such as hatchability, incubation weight loss, and bacterial penetration, would provide a basis for establishing grading boundaries according to their biological and operational significance rather than expert convention alone.

\section{Conclusion}

This study formulated eggshell translucency grading as a multi-expert ordinal learning problem, combining label-free image representations with a shared ordinal score and expert-specific thresholds. The proposed model achieved competitive predictive performance while describing expert grading behavior with only six expert-specific parameters. Rather than treating expert disagreement as labeling error or resolving it through consensus, the framework retained and explicitly modeled these differences. The learned thresholds revealed systematic differences in category boundaries, particularly between Grades~2 and~3. However, the superior probabilistic performance of more flexible models indicated that threshold differences alone could not explain all disagreement. The limited associations with physical shell properties further indicate that the learned score represents a visual assessment of translucency rather than a direct measure of shell quality. Nevertheless, rather than simply automating the assignment of existing grades, the proposed approach provides an interpretable basis for understanding, comparing, and calibrating expert assessments.

\appendices

\section{Inter-rater analysis metrics}
\label{app:Inter-rater-analysis}
This appendix defines the two chance-corrected agreement measures used in Section~\ref{sec_inter_rater}. Throughout, $c, k \in \{1, \dots, K\}$ index grades, with $K = 3$.

\subsection{Weighted Cohen's Kappa}
\label{subsec:cohen}
Raw percentage agreement overstates reliability because some agreement occurs by chance. Cohen's $\kappa$ corrects for this \cite{cohen1960coefficient}:
\begin{equation}
    \kappa = \frac{p_o - p_e}{1 - p_e}
\label{eq:kappa}
\end{equation}
where $p_o$ is the observed proportion of agreement and $p_e$ the proportion expected by chance from the two raters' marginal grade distributions. A value of $\kappa = 1$ indicates perfect agreement and $\kappa = 0$ chance-level agreement.

For ordinal grades, a disagreement between Grades~1 and 3 is more serious than one between adjacent grades. The weighted $\kappa$ \cite{cohen1968kappa} accounts for this by assigning a disagreement weight $w_{ck}$ to each pair of grades:
\begin{equation}
\kappa_w = 1 - \frac{\sum_{c,k} w_{ck}\, \pi^{\mathrm{obs}}_{ck}}{\sum_{c,k} w_{ck}\, \pi^{\mathrm{exp}}_{ck}},
\qquad
w_{ck} = \frac{(c - k)^2}{(K - 1)^2},
\label{eq:weighted_kappa}
\end{equation}
where $\pi^{\mathrm{obs}}_{ck}$ is the observed proportion of eggs graded $c$ by the first rater and $k$ by the second, and $\pi^{\mathrm{exp}}_{ck} = \pi_{c\cdot}\,\pi_{\cdot k}$ is the proportion expected under independence of the two raters' marginal distributions. Quadratic weights were used throughout. Following Landis et al.~\cite{landis1977measurement}, values of 0.21--0.40, 0.41--0.60, and 0.61--0.80 are conventionally described as fair, moderate, and substantial agreement, although the authors note that these divisions are arbitrary.

\subsection{Krippendorff's Alpha}
\label{subsec:krippendorff}
Cohen's $\kappa$ applies to pairs of raters. Krippendorff's $\alpha$ generalizes chance-corrected agreement to any number of raters and levels of measurement and accommodates missing ratings \cite{hayes2007answering,krippendorff2018content,artstein2008inter}, which allowed all 2,878 eggs to be included. It is defined as
\begin{equation}
\alpha = 1 - \frac{D_o}{D_e},
\label{eq:alpha}
\end{equation}
where $D_o$ and $D_e$ are the observed and chance-expected disagreement. Both are computed from the coincidence matrix $o_{ck}$, which counts, over all eggs with at least two ratings, the pairs of ratings with grades $c$ and $k$, each egg's pairs weighted by $1/(m_u - 1)$, where $m_u$ is its number of ratings. With $n_c = \sum_k o_{ck}$ and $n = \sum_c n_c$,
\begin{equation}
D_o = \frac{1}{n} \sum_{c} \sum_{k} o_{ck}\, \delta^2_{ck},
\qquad
D_e = \frac{1}{n(n - 1)} \sum_{c} \sum_{k} n_c\, n_k\, \delta^2_{ck}.
\label{eq:alpha_disagreement}
\end{equation}
For ordinal data, the distance between grades $c \le k$ depends on how many ratings lie between them \cite{krippendorff2018content}:
\begin{equation}
\delta^2_{ck} = \left( \sum_{g=c}^{k} n_g - \frac{n_c + n_k}{2} \right)^2.
\label{eq:alpha_ordinal}
\end{equation}
A value of $\alpha = 1$ indicates perfect reliability and $\alpha = 0$ chance-level agreement; $\alpha$ becomes negative when disagreement exceeds chance. Krippendorff et al.~\cite{krippendorff2004reliability} recommends $\alpha \ge 0.800$ for firm conclusions and treats $\alpha \ge 0.667$ as the lowest value supporting tentative conclusions.

\section{Comparison methods}
\label{app:com_methods}
All comparison models used the same inputs and training protocol as the proposed model. The input for egg $i$ was its frozen BYOL-ConvNeXt feature vector $\tilde{\mathbf{h}}_i \in \mathbb{R}^{768}$, standardized with statistics from the training partition of the current fold. Each model produced an expert-specific grade distribution $\mathbf{p}^{(e)}_i = (p^{(e)}_{i1}, p^{(e)}_{i2}, p^{(e)}_{i3})$, which was used for evaluation. Models were trained on the set $\mathcal{O}$ of observed egg-expert ratings ($|\mathcal{O}| = 8{,}607$), so the 27 missing E2 ratings did not contribute to any loss. Unless stated otherwise, parameters were optimized with AdamW, with learning rate and weight decay selected within each outer fold on its inner validation partition and early stopping based on validation NLL. The same cross-validation folds were used for all models.

\subsection{Annotator-confusion model (Tanno)}
\label{app:tanno}
The annotator-confusion model separates a shared latent class prediction from the way each expert reports that class \cite{tanno2019learning}. A linear head maps the features to a latent class distribution shared by all experts:
\begin{equation}
\boldsymbol{\pi}_i = \operatorname{softmax}\!\left( \mathbf{W} \tilde{\mathbf{h}}_i + \mathbf{c} \right),
\qquad \mathbf{W} \in \mathbb{R}^{3 \times 768},\; \mathbf{c} \in \mathbb{R}^{3}.
\label{eq:tanno_latent}
\end{equation}
Each expert $e$ is represented by a confusion matrix $\mathbf{A}^{(e)} \in \mathbb{R}^{3 \times 3}$ whose entries give the probability of reporting grade $k$ when the latent class is $j$:
\begin{equation}
A^{(e)}_{kj} = P\!\left( y_{ie} = k \mid y^{*}_i = j, e \right),
\qquad
\mathbf{A}^{(e)}_{\cdot j} = \operatorname{softmax}\!\left( \mathbf{L}^{(e)}_{\cdot j} \right).
\label{eq:tanno_confusion}
\end{equation}
The column-wise softmax over free logits $\mathbf{L}^{(e)}$ keeps each column on the probability simplex without projection. The expert-specific prediction is $\mathbf{p}^{(e)}_i = \mathbf{A}^{(e)} \boldsymbol{\pi}_i$, and the model is trained with the trace-regularized loss of Tanno et al.~\cite{tanno2019learning}:
\begin{equation}
\mathcal{L}_{\mathrm{Tanno}} = -\frac{1}{|\mathcal{O}|} \sum_{(i,e) \in \mathcal{O}} \log p^{(e)}_{i, y_{ie}} \;+\; \lambda \sum_{e=1}^{E} \operatorname{tr}\!\left( \mathbf{A}^{(e)} \right),
\label{eq:tanno_loss}
\end{equation}
where $\lambda > 0$ controls the strength of the regularization. The model has 2,334 trainable parameters: 2,307 in the latent class head and $E \times 3 \times 3 = 27$ in the confusion logits.
 
\subsection{CrowdLayer-MW}
\label{app:crowdlayer}
CrowdLayer-MW also starts from the shared class distribution in Eq.~\eqref{eq:tanno_latent}, but applies an expert-specific matrix-weighted transformation rather than a probabilistic confusion matrix \cite{rodrigues2018deep}. The resulting reported-grade probabilities are
\begin{equation}
\mathbf{p}^{(e)}_i = \operatorname{softmax}\!\left( \mathbf{M}^{(e)} \boldsymbol{\pi}_i \right),
\label{eq:crowdlayer}
\end{equation}
where $M^{(e)}_{kj}$ weights latent class $j$ toward reported grade $k$. As in the reference implementation, $\mathbf{M}^{(e)}$ acts on class probabilities rather than logits, is initialized as the identity matrix, and has no bias term. Unlike the Tanno model, $\mathbf{M}^{(e)}$ is unconstrained and is not interpretable as a confusion matrix. The model is trained by minimizing the NLL of Eq.~\eqref{eq:crowdlayer} over $\mathcal{O}$ and has 2,334 trainable parameters: 2,307 in the shared head and 27 in the expert matrices.
 
\subsection{Multi-task CORAL}
\label{app:coral}
Following the multi-task CORAL formulation of Biasetton et al.~\cite{biasetton},
we assigned each expert an independent CORAL head \cite{cao_rank_2020}. For expert \(e\), the head predicts two cumulative probabilities, \(q^{(e)}_{ik}=P(y_{ie}>k)\) for \(k\in\{1,2\}\). The two binary tasks share a weight vector and differ in their biases:
\begin{equation}
q^{(e)}_{ik} = \sigma\!\left( \mathbf{w}^{(e)\top} \tilde{\mathbf{h}}_i + b^{(e)}_k \right).
\label{eq:coral}
\end{equation}
Even though Biasetton et al.~\cite{biasetton} write the head with a separate weight row per binary task, we used the shared weights, with which the cumulative probabilities are rank-consistent ($q^{(e)}_{i1} \ge q^{(e)}_{i2}$) whenever $b^{(e)}_1 \ge b^{(e)}_2$, which Cao et al.~\cite{cao_rank_2020} show holds at the optimum of the training loss. The biases were initialized in descending order and the grade probabilities were obtained as
\begin{equation}
p^{(e)}_{i1} = 1 - q^{(e)}_{i1},
\qquad
p^{(e)}_{i2} = q^{(e)}_{i1} - q^{(e)}_{i2},
\qquad
p^{(e)}_{i3} = q^{(e)}_{i2}.
\label{eq:coral_probs}
\end{equation}
Training used the binary cross-entropy between $q^{(e)}_{ik}$ and the cumulative targets $\mathbb{1}\{y_{ie} > k\}$, summed over $k$ and averaged over $\mathcal{O}$. In contrast to the proposed model, each expert has its own direction $\mathbf{w}^{(e)}$ through the feature space. The model has 2,310 trainable parameters, all expert-specific ($E \times (768 + 2)$).

\subsection{Multi-annotator deep learning (MaDL)}
\label{app:madl}
MaDL allows the annotator response to depend on both expert identity and image features \cite{herde2023multiannotator}. Starting from the shared latent class distribution in Eq.~\eqref{eq:tanno_latent}, its annotator-performance model estimates
\begin{equation}
A^{(e)}_{i,kj} = P\!\left( y_{ie} = k \mid y^{*}_i = j, \tilde{\mathbf{h}}_i, e \right),
\label{eq:madl_annotator}
\end{equation}
computed by concatenating a learned expert embedding with a linear embedding of $\tilde{\mathbf{h}}_i$ and passing the result through one ReLU hidden layer to the $3 \times 3$ output. Because $\mathbf{A}^{(e)}_i$ depends on the image, expert behavior can vary from egg to egg, which distinguishes MaDL from the fixed per-expert matrices of the Tanno and CrowdLayer-MW models. The expert-specific prediction marginalizes over the latent class, $\mathbf{p}^{(e)}_i = \mathbf{A}^{(e)}_i \boldsymbol{\pi}_i$, and the model is trained by minimizing its NLL over $\mathcal{O}$.
 
The official MaDL implementation was adapted to the shared features, folds, and missing-rating mask. The unconstrained (full) confusion form was used, with the output bias initialized from a prior annotator accuracy of $\eta = 0.8$. The kernel-based annotator weighting was disabled because it is designed to down-weight redundant annotators in large crowds and is not meaningful for three fixed experts. The model has 28,548 trainable parameters: 2,307 in the latent class head and 26,241 in the annotator-performance model.

\subsection{Expert-marginal null model}
\label{app:expert-marginal}
The null model ignores the image and predicts each expert's grade frequencies in the training partition:
\begin{equation}
p^{(e)}_{ic} = \frac{n_{ec}}{\sum_{k=1}^{K} n_{ek}},
\label{eq:null}
\end{equation}
where $n_{ec}$ is the number of training eggs assigned grade $c$ by expert $e$, with missing ratings excluded. Predictions are therefore constant across eggs and measure how well the ratings can be predicted from grading frequencies alone.

\subsection{Shared-threshold model}
\label{app:shared-threshold}
The shared-threshold model is identical to the proposed model (Section~\ref{sec_expert_specific}) except that a single pair of ordered thresholds $b_1 < b_2$ replaces the expert-specific thresholds:
\begin{equation}
P\!\left( y_{ie} \le k \mid z_i \right) = \sigma\!\left( b_k - z_i \right), \qquad k \in \{1, 2\},
\label{eq:shared_threshold}
\end{equation}
for every expert $e$. All experts are therefore assumed to convert the common score $z_i$ into grades using identical boundaries. The thresholds use the same midpoint-and-width parameterization, and training follows the same procedure as the proposed model. The model has 771 trainable parameters: 768 feature weights, one intercept, and two threshold parameters.

\section*{Acknowledgment}
The authors would like to thank the support from the Mississippi Agricultural and Forestry Experiment Station (MAFES) and the U.S. Department of Agriculture (USDA) Hatch Multi-State project under accession number MIS-300023. Any opinions, findings, conclusions, or recommendations expressed in this publication are those of the authors and should not be construed to represent any views of the funding agency and/or the institutions that the authors are affiliated with.

During the preparation of this work the author(s) used Generative AI (Gemini) in order to improve language clarity, refine sentence structure, and assist with formatting. After using these tools/services, the author(s) reviewed and edited the content as needed and take(s) full responsibility for the content of the publication.

\bibliographystyle{IEEEtran}
\bibliography{ref}

@article{CastroJunior2025,
  author  = {de Castro J\'{u}nior, S\'{e}rgio Lu\'{i}s and C\^{a}ndido, Ana Elisa Cust\'{o}dio Montes and de Sousa Silva, Ana Carolina and Oliveira da Silva, Iran Jos\'{e}},
  title   = {Translucency of chicken eggs: proposal of an automated system for analysis and classification},
  journal = {Poultry Science},
  volume  = {104},
  number  = {10},
  pages   = {105612},
  year    = {2025},
  doi     = {10.1016/j.psj.2025.105612}
}

@article{Wang2019,
  author  = {Wang, De-He and Chen, Hui and Zhou, Rong-Yan and Huang, Chen-Xuan and Gao, Hui-Xian and Fan, Bao-Liang and Liu, Guo-Jia and Ning, Zhong-Hua},
  title   = {Study of measurement methods on phenotype of translucent eggs},
  journal = {Poultry Science},
  volume  = {98},
  number  = {12},
  pages   = {6677--6683},
  year    = {2019},
  doi     = {10.3382/ps/pez539}
}

@article{Wang2017,
  author  = {Wang, De-He and Li, Y.-J. and Liu, L. and Liu, J.-S. and Bao, M. and Yang, N. and Zhuo-Cheng, H. and Ning, Zhong-Hua},
  title   = {Traits of eggshells and shell membranes of translucent eggs},
  journal = {Poultry Science},
  volume  = {96},
  number  = {2},
  pages   = {351--358},
  year    = {2017},
  doi     = {10.3382/ps/pew328}
}

@article{Xuan2024,
  author  = {Xuan, Lu and Zheng, Jiangxia},
  title   = {Translucent eggs of laying hens: a review},
  journal = {Poultry Science},
  volume  = {103},
  number  = {9},
  pages   = {103983},
  year    = {2024},
  doi     = {10.1016/j.psj.2024.103983}
}

@article{KroetzNeto2024,
  author  = {Kroetz Neto, F. L. and Barbosa, B. B. and Novaes, G. A. and Blank, M. H. and Fireman, A. K. A. T. and Burin Junior, \'{A}. and Pereira, R. J. G.},
  title   = {Eggshell translucency: its relationship with specific gravity and eggshell color and its influence on broiler egg weight loss, hatchability, and embryonic mortalities},
  journal = {Poultry Science},
  volume  = {103},
  number  = {5},
  pages   = {103528},
  year    = {2024},
  doi     = {10.1016/j.psj.2024.103528}
}

@article{Liu2023,
  author  = {Liu, G.-Y. and Shi, L. and Chen, Y.-F. and Chen, H. and Zhang, C. and Wang, Y.-T. and Ning, Z.-H. and Wang, D.-H.},
  title   = {Estimation of genetic parameters of eggshell translucency and production traits in different genotypes of laying hens},
  journal = {Poultry Science},
  volume  = {102},
  number  = {5},
  pages   = {102616},
  year    = {2023},
  doi     = {10.1016/j.psj.2023.102616}
}

@article{Chousalkar2010,
  author  = {Chousalkar, K. K. and Flynn, P. and Sutherland, M. and Roberts, J. R. and Cheetham, B. F.},
  title   = {Recovery of {S}almonella and {E}scherichia coli from commercial egg shells and effect of translucency on bacterial penetration in eggs},
  journal = {International Journal of Food Microbiology},
  volume  = {142},
  number  = {1-2},
  pages   = {207--213},
  year    = {2010},
  doi     = {10.1016/j.ijfoodmicro.2010.06.029}
}

@article{Orellana2023,
  author  = {Orellana, L. and Neves, D. and Krehling, J. and Burin, R. and Soster, P. and Almeida, L. and Macklin, K.},
  title   = {Effect of translucency and eggshell color on broiler breeder egg hatchability and hatch chick weight},
  journal = {Poultry Science},
  volume  = {102},
  number  = {9},
  pages   = {102866},
  year    = {2023},
  doi     = {10.1016/j.psj.2023.102866}
}

@article{WANG2026,
title = {Eggshell translucency and its association with hatch success in broiler breeder eggs: Insights from field data},
journal = {Poultry Science},
volume = {105},
number = {12},
pages = {107666},
year = {2026},
issn = {0032-5791},
doi = {https://doi.org/10.1016/j.psj.2026.107666},
url = {https://www.sciencedirect.com/science/article/pii/S0032579126013003},
author = {Jinquan Wang and Cristiano Bortoluzzi and Jia Zhen and Leticia Orellana and Matthew Hughes and Ken Macklin and Chongxiao Chen and Adam Davis and Chance Williams and Mark Lemons and Duarte Neves and Austin Jasek and Colwayne Morris and Raquel Burin},
}

@mastersthesis{Morris2025,
  author = {Morris, C. A.},
  title  = {Evaluating the use of translucency score as an effective parameter of eggshell quality},
  school = {Mississippi State University},
  year   = {2025},
  url    = {https://scholarsjunction.msstate.edu/td/6538}
}

@techreport{NASS2026,
  author      = {{USDA National Agricultural Statistics Service}},
  title       = {Chickens and Eggs 2025 Summary},
  institution = {United States Department of Agriculture},
  year        = {2026},
  month       = {February},
  url         = {https://www.nass.usda.gov/Publications/Todays_Reports/reports/ckegan26.pdf}
}

@article{grill2020byol,
  author  = {Grill, Jean-Bastien and Strub, Florian and Altch{\'e}, Florent and Tallec, Corentin and Richemond, Pierre H. and Buchatskaya, Elena and Doersch, Carl and Pires, Bernardo Avila and Guo, Zhaohan Daniel and Azar, Mohammad Gheshlaghi and Piot, Bilal and Kavukcuoglu, Koray and Munos, R{\'e}mi and Valko, Michal},
  title   = {Bootstrap your own latent: a new approach to self-supervised learning},
  journal = {Advances in Neural Information Processing Systems (NeurIPS)},
  volume  = {33},
  year    = {2020},
  doi     = {10.48550/arXiv.2006.07733}
}

@inproceedings{locatello2019challenging,
  author    = {Locatello, Francesco and Bauer, Stefan and Lucic, Mario and R\"{a}tsch, Gunnar and Gelly, Sylvain and Sch\"{o}lkopf, Bernhard and Bachem, Olivier},
  title     = {Challenging common assumptions in the unsupervised learning of disentangled representations},
  booktitle = {Proceedings of the 36th International Conference on Machine Learning (ICML)},
  pages     = {4114--4124},
  year      = {2019}
}

@article{frenay2014classification,
  author  = {Fr\'{e}nay, Beno\^{i}t and Verleysen, Michel},
  title   = {Classification in the presence of label noise: a survey},
  journal = {IEEE Transactions on Neural Networks and Learning Systems},
  volume  = {25},
  number  = {5},
  pages   = {845--869},
  year    = {2014},
  doi     = {10.1109/TNNLS.2013.2292894}
}

@article{song2022learning,
  author  = {Song, Hwanjun and Kim, Minseok and Park, Dongmin and Shin, Yooju and Lee, Jae-Gil},
  title   = {Learning from noisy labels with deep neural networks: a survey},
  journal = {IEEE Transactions on Neural Networks and Learning Systems},
  volume  = {34},
  number  = {11},
  pages   = {8135--8153},
  year    = {2022},
  doi     = {10.1109/TNNLS.2022.3152527}
}

@inproceedings{northcutt2021pervasive,
  author    = {Northcutt, Curtis G. and Athalye, Anish and Mueller, Jonas},
  title     = {Pervasive label errors in test sets destabilize machine learning benchmarks},
  booktitle = {Advances in Neural Information Processing Systems (NeurIPS), Datasets and Benchmarks Track},
  year      = {2021}
}

@article{aroyo2015truth,
  author  = {Aroyo, Lora and Welty, Chris},
  title   = {Truth is a lie: crowd truth and the seven myths of human annotation},
  journal = {AI Magazine},
  volume  = {36},
  number  = {1},
  pages   = {15--24},
  year    = {2015}
}

@inproceedings{plank2022problem,
  author    = {Plank, Barbara},
  title     = {The ``problem'' of human label variation: on ground truth in data, modeling and evaluation},
  booktitle = {Proceedings of the 2022 Conference on Empirical Methods in Natural Language Processing (EMNLP)},
  year      = {2022}
}

@article{uma2021learning,
  author  = {Uma, Alexandra N. and Fornaciari, Tommaso and Hovy, Dirk and Paun, Silviu and Plank, Barbara and Poesio, Massimo},
  title   = {Learning from disagreement: a survey},
  journal = {Journal of Artificial Intelligence Research},
  volume  = {72},
  pages   = {1385--1470},
  year    = {2021}
}

@article{altman2006dichotomizing,
  author  = {Altman, Douglas G. and Royston, Patrick},
  title   = {The cost of dichotomising continuous variables},
  journal = {BMJ},
  volume  = {332},
  number  = {7549},
  pages   = {1080},
  year    = {2006},
  doi     = {10.1136/bmj.332.7549.1080}
}

@article{maccallum2002practice,
  author  = {MacCallum, Robert C. and Zhang, Shaobo and Preacher, Kristopher J. and Rucker, Derek D.},
  title   = {On the practice of dichotomization of quantitative variables},
  journal = {Psychological Methods},
  volume  = {7},
  number  = {1},
  pages   = {19--40},
  year    = {2002}
}

@inproceedings{
adamw,
title={Decoupled Weight Decay Regularization},
author={Ilya Loshchilov and Frank Hutter},
booktitle={International Conference on Learning Representations},
year={2019},
url={https://openreview.net/forum?id=Bkg6RiCqY7},
}

@article{vandermaaten2008tsne,
  author  = {van der Maaten, Laurens and Hinton, Geoffrey},
  title   = {Visualizing data using {t-SNE}},
  journal = {Journal of Machine Learning Research},
  volume  = {9},
  pages   = {2579--2605},
  year    = {2008}
}

@article{cohen1968kappa,
  author  = {Cohen, Jacob},
  title   = {Weighted kappa: nominal scale agreement with provision for scaled disagreement or partial credit},
  journal = {Psychological Bulletin},
  volume  = {70},
  number  = {4},
  pages   = {213--220},
  year    = {1968},
  doi     = {10.1037/h0026256}
}

@book{krippendorff2018content,
  author    = {Krippendorff, Klaus},
  title     = {Content Analysis: An Introduction to Its Methodology},
  edition   = {4},
  publisher = {SAGE Publications},
  year      = {2018}
}

@article{landis1977measurement,
  author  = {Landis, J. Richard and Koch, Gary G.},
  title   = {The measurement of observer agreement for categorical data},
  journal = {Biometrics},
  volume  = {33},
  number  = {1},
  pages   = {159--174},
  year    = {1977}
}

@article{Murphy1971ANO,
  title={A Note on the Ranked Probability Score},
  author={Allan H. Murphy},
  journal={Journal of Applied Meteorology},
  year={1971},
  volume={10},
  pages={155-155},
  url={https://api.semanticscholar.org/CorpusID:120291538}
}

@article{cohen1960coefficient,
  author  = {Cohen, Jacob},
  title   = {A coefficient of agreement for nominal scales},
  journal = {Educational and Psychological Measurement},
  volume  = {20},
  number  = {1},
  pages   = {37--46},
  year    = {1960},
  doi     = {10.1177/001316446002000104}
}

@article{hayes2007answering,
  author  = {Hayes, Andrew F. and Krippendorff, Klaus},
  title   = {Answering the call for a standard reliability measure for coding data},
  journal = {Communication Methods and Measures},
  volume  = {1},
  number  = {1},
  pages   = {77--89},
  year    = {2007},
  doi     = {10.1080/19312450709336664}
}

@article{krippendorff2004reliability,
  author  = {Krippendorff, Klaus},
  title   = {Reliability in content analysis: some common misconceptions and recommendations},
  journal = {Human Communication Research},
  volume  = {30},
  number  = {3},
  pages   = {411--433},
  year    = {2004},
  doi     = {10.1111/j.1468-2958.2004.tb00738.x}
}

@article{artstein2008inter,
  author  = {Artstein, Ron and Poesio, Massimo},
  title   = {Inter-coder agreement for computational linguistics},
  journal = {Computational Linguistics},
  volume  = {34},
  number  = {4},
  pages   = {555--596},
  year    = {2008},
  doi     = {10.1162/coli.07-034-R2}
}

@inproceedings{tanno2019learning,
  author    = {Tanno, Ryutaro and Saeedi, Ardavan and Sankaranarayanan, Swami and Alexander, Daniel C. and Silberman, Nathan},
  title     = {Learning From Noisy Labels by Regularized Estimation of Annotator Confusion},
  booktitle = {Proceedings of the IEEE/CVF Conference on Computer Vision and Pattern Recognition},
  pages     = {11244--11253},
  year      = {2019},
  doi       = {10.1109/CVPR.2019.01150},
  url       = {https://openaccess.thecvf.com/content_CVPR_2019/html/Tanno_Learning_From_Noisy_Labels_by_Regularized_Estimation_of_Annotator_Confusion_CVPR_2019_paper.html}
}

@article{herde2023multiannotator,
  author  = {Herde, Marek and Huseljic, Denis and Sick, Bernhard},
  title   = {Multi-annotator Deep Learning: A Probabilistic Framework for Classification},
  journal = {Transactions on Machine Learning Research},
  year    = {2023},
  url     = {https://openreview.net/forum?id=MgdoxzImlK}
}

@inproceedings{gao2022learning,
  author    = {Gao, Zhengqi and Sun, Fan-Keng and Yang, Mingran and Ren, Sucheng and Xiong, Zikai and Engeler, Marc and Burazer, Antonio and Wildling, Linda and Daniel, Luca and Boning, Duane S.},
  title     = {Learning from Multiple Annotator Noisy Labels via Sample-Wise Label Fusion},
  booktitle = {Computer Vision -- ECCV 2022},
  series    = {Lecture Notes in Computer Science},
  volume    = {13684},
  pages     = {407--422},
  year      = {2022},
  publisher = {Springer},
  doi       = {10.1007/978-3-031-20053-3_24},
  url       = {https://link.springer.com/chapter/10.1007/978-3-031-20053-3_24}
}

@inproceedings{nguyen2024noisy,
  author    = {Nguyen, Tri and Ibrahim, Shahana and Fu, Xiao},
  title     = {Noisy Label Learning with Instance-Dependent Outliers: Identifiability via Crowd Wisdom},
  booktitle = {Advances in Neural Information Processing Systems},
  volume    = {37},
  pages     = {97261--97298},
  year      = {2024},
  publisher = {Curran Associates, Inc.},
  doi       = {10.52202/079017-3085},
  url       = {https://proceedings.neurips.cc/paper_files/paper/2024/hash/b05e6a11df6eacb600074a42bb28ae52-Abstract-Conference.html}
}

@inproceedings{schmarje2022one,
  author    = {Schmarje, Lars and Grossmann, Vasco and Zelenka, Claudius and Dippel, Sabine and Kiko, Rainer and Oszust, Mariusz and Pastell, Matti and Stracke, Jenny and Valros, Anna and Volkmann, Nina and Koch, Reinhard},
  title     = {Is One Annotation Enough? A Data-Centric Image Classification Benchmark for Noisy and Ambiguous Label Estimation},
  booktitle = {Advances in Neural Information Processing Systems},
  volume    = {35},
  pages     = {33215--33232},
  year      = {2022},
  publisher = {Curran Associates, Inc.},
  doi       = {10.52202/068431-2407},
  url       = {https://proceedings.neurips.cc/paper_files/paper/2022/hash/d6c03035b8bc551f474f040fe8607cab-Abstract-Datasets_and_Benchmarks.html}
}

@inproceedings{peterson2019human,
  author    = {Peterson, Joshua C. and Battleday, Ruairidh M. and Griffiths, Thomas L. and Russakovsky, Olga},
  title     = {Human Uncertainty Makes Classification More Robust},
  booktitle = {Proceedings of the IEEE/CVF International Conference on Computer Vision},
  pages     = {9617--9626},
  year      = {2019},
  doi       = {10.1109/ICCV.2019.00971},
  url       = {https://openaccess.thecvf.com/content_ICCV_2019/html/Peterson_Human_Uncertainty_Makes_Classification_More_Robust_ICCV_2019_paper.html}
}

@article{chu2005gaussian,
  author  = {Chu, Wei and Ghahramani, Zoubin},
  title   = {Gaussian Processes for Ordinal Regression},
  journal = {Journal of Machine Learning Research},
  volume  = {6},
  number  = {35},
  pages   = {1019--1041},
  year    = {2005},
  url     = {https://jmlr.org/papers/v6/chu05a.html}
}

@unpublished{lakshminarayanan2013inferring,
  author       = {Lakshminarayanan, Balaji and Teh, Yee Whye},
  title        = {Inferring Ground Truth from Multi-Annotator Ordinal Data: A Probabilistic Approach},
  note         = {arXiv preprint arXiv:1305.0015},
  year         = {2013},
  eprint       = {1305.0015},
  archiveprefix = {arXiv},
  primaryclass = {stat.ML},
  url          = {https://arxiv.org/abs/1305.0015}
}

@inproceedings{rodrigues2018deep,
  title={Deep learning from crowds},
  author={Filipe Rodrigues and Francisco C{\^a}mara Pereira},
  booktitle={AAAI Conference on Artificial Intelligence},
  year={2017},
  url={https://api.semanticscholar.org/CorpusID:19179988}
}

@article{cao_rank_2020,
	title = {Rank consistent ordinal regression for neural networks with application to age estimation},
	volume = {140},
	issn = {0167-8655},
	url = {https://www.sciencedirect.com/science/article/pii/S016786552030413X},
	doi = {10.1016/j.patrec.2020.11.008},
	urldate = {2026-09-23},
	journal = {Pattern Recognition Letters},
	author = {Cao, Wenzhi and Mirjalili, Vahid and Raschka, Sebastian},
	month = dec,
	year = {2020},
	pages = {325--331},
}

@article{biasetton,
author = {Biasetton, Nicolò and Ricciardi, Riccardo and Salmaso, Luigi and Zuccolotto, Paola},
title = {How Well Do Ratings Reflect Sentiment? Evidence From a Large Italian Review Corpus},
journal = {Applied Stochastic Models in Business and Industry},
volume = {42},
number = {2},
pages = {e70090},
doi = {https://doi.org/10.1002/asmb.70090},
url = {https://onlinelibrary.wiley.com/doi/abs/10.1002/asmb.70090},
eprint = {https://onlinelibrary.wiley.com/doi/pdf/10.1002/asmb.70090},
year = {2026}
}

@inproceedings{liu2022convnet,
  author    = {Liu, Zhuang and Mao, Hanzi and Wu, Chao-Yuan and Feichtenhofer, Christoph and Darrell, Trevor and Xie, Saining},
  title     = {A {ConvNet} for the 2020s},
  booktitle = {Proceedings of the IEEE/CVF Conference on Computer Vision and Pattern Recognition},
  pages     = {11976--11986},
  year      = {2022},
  doi       = {10.1109/CVPR52688.2022.01167},
  url       = {https://openaccess.thecvf.com/content/CVPR2022/html/Liu_A_ConvNet_for_the_2020s_CVPR_2022_paper.html}
}

@article{vargas2020cumulative,
  author  = {Vargas-Yun, V{\'i}ctor Manuel and Guti{\'e}rrez, Pedro Antonio and Herv{\'a}s-Mart{\'i}nez, C{\'e}sar},
  title   = {Cumulative Link Models for Deep Ordinal Classification},
  journal = {Neurocomputing},
  volume  = {401},
  pages   = {48--58},
  year    = {2020},
  doi     = {10.1016/j.neucom.2020.03.034},
  url     = {https://doi.org/10.1016/j.neucom.2020.03.034}
}

@article{grm1968,
author = {Samejima, Fumi},
title = {ESTIMATION OF LATENT ABILITY USING A RESPONSE PATTERN OF GRADED SCORES},
journal = {ETS Research Bulletin Series},
volume = {1968},
number = {1},
pages = {i-169},
doi = {https://doi.org/10.1002/j.2333-8504.1968.tb00153.x},
url = {https://onlinelibrary.wiley.com/doi/abs/10.1002/j.2333-8504.1968.tb00153.x},
eprint = {https://onlinelibrary.wiley.com/doi/pdf/10.1002/j.2333-8504.1968.tb00153.x},
year = {1968}
}

@article{bain1992eggshell,
  author  = {Bain, M. M.},
  title   = {Eggshell strength: A relationship between the mechanism of failure and the ultrastructural organisation of the mammillary layer},
  journal = {British Poultry Science},
  year    = {1992},
  volume  = {33},
  number  = {2},
  pages   = {303--319},
  doi     = {10.1080/00071669208417469}
}

@article{chousalkar2010recovery,
  author  = {Chousalkar, K. K. and Flynn, P. and Sutherland, M. and Roberts, J. R. and Cheetham, B. F.},
  title   = {Recovery of {Salmonella} and {Escherichia coli} from commercial egg shells and effect of translucency on bacterial penetration in eggs},
  journal = {International Journal of Food Microbiology},
  year    = {2010},
  volume  = {142},
  number  = {1--2},
  pages   = {207--213},
  doi     = {10.1016/j.ijfoodmicro.2010.06.029}
}

@article{talbot1974study,
  author  = {Talbot, C. J. and Tyler, C.},
  title   = {A study of the fundamental cause of natural translucent areas in egg shells},
  journal = {British Poultry Science},
  year    = {1974},
  volume  = {15},
  number  = {2},
  pages   = {197--204},
  doi     = {10.1080/00071667408416096}
}

@article{xuan2023research,
  author  = {Xuan, L. and Shi, X. and Xu, G. and Zheng, J.},
  title   = {Research note: Three-dimensional microstructural basis for chicken eggshell translucency},
  journal = {Poultry Science},
  year    = {2023},
  volume  = {102},
  number  = {12},
  pages   = {103149},
  doi     = {10.1016/j.psj.2023.103149}
}

\end{document}